\documentclass[letterpaper]{article}
\usepackage[preprint]{aaai2027}
\usepackage[hyphens]{url}
\usepackage{graphicx}
\usepackage{natbib}
\usepackage{caption}
\usepackage{algorithm}
\usepackage{algorithmic}

\usepackage{newfloat}
\usepackage{listings}
\DeclareCaptionStyle{ruled}{labelfont=normalfont,labelsep=colon,strut=off}
\floatstyle{ruled}
\newfloat{listing}{tb}{lst}{}
\floatname{listing}{Listing}

\usepackage{booktabs}
\usepackage{multirow}
\usepackage{threeparttable}
\usepackage{amsmath}
\usepackage{makecell}
\usepackage{pifont}
\usepackage{amssymb}
\usepackage{subcaption}

\title{ParS3R: Feed-Forward Part-Aware Hierarchical\\ Semantic 3D Scene Reconstruction}

\author{
    Tianchi Luan\textsuperscript{\rm 1,2},
    Yuze Wang\textsuperscript{\rm 1,2},
    Yue Qi\textsuperscript{\rm 1,2}\corresponding
}

\affiliations{
    \textsuperscript{\rm 1}State Key Laboratory of Virtual Reality Technology and Systems\\
    School of Computer Science and Engineering, Beihang University, Beijing 100191, China\\
    \textsuperscript{\rm 2}Qingdao Research Institute of Beihang University, Qingdao, China\\
    tcluan@buaa.edu.cn, yuzewang1998@buaa.edu.cn, qy@buaa.edu.cn
}

\begin{document}

\maketitle

\begin{abstract}
Part-aware hierarchical semantic 3D reconstruction seeks to recover scene geometry together with nested semantic regions across object-to-part granularities. However, existing methods either require per-scene optimization or assume access to pre-existing 3D models. To bridge feed-forward reconstruction and scene-level object-to-part understanding, we propose ParS3R, a framework for multi-granularity semantic 3D reconstruction. Because geometry-oriented features provide insufficient appearance cues for distinguishing fine-grained parts, we introduce a geometry--appearance dual-stream representation that grounds semantic prediction in stable 3D structures while incorporating complementary appearance cues. Furthermore, to address view-inconsistent segmentation masks and maintain coarse-to-fine semantic consistency, we develop a hierarchical contrastive training scheme that aligns multi-view and multi-level supervision within a shared 3D space. We also introduce PartScene, a scene-level benchmark with variable-depth object-to-part annotations and a granularity-aligned evaluation protocol for indoor and outdoor scenes. Extensive experiments show that ParS3R substantially improves 3D region recovery across coarse, medium, and fine semantic granularities, with particularly pronounced gains at fine-grained part levels. The project page is at \url{https://uan021112.github.io/ParS3R/}.

\end{abstract}

\section{Introduction}

3D scene representations are fundamental to building spatial intelligence systems that can understand and interact with the real world. Recent advances in radiance fields and 3D Gaussian splatting have greatly improved scene reconstruction from unconstrained photo collections~\cite{wang2024wegsinthewildefficient3d,wang2025look}, sparse-view inputs~\cite{jiang2026trace}, aerial-to-street views~\cite{Wang_2026_CVPR_Urban_GS}, and continual multi-scene storage~\cite{wang2024scarf}. Beyond geometry and appearance, incorporating rich semantics~\cite{qu2023sg_nerf} enables downstream tasks such as robotic interaction~\cite{su2025ova}, virtual exploration of real-world scenes~\cite{wang2026malegs}, referring and interactive scene segmentation~\cite{bao2025seg,tao2026carf,tao2026geocga}, and fine-grained scene editing~\cite{wang2023rip,wang2025rise}.

Semantics in real-world scenes are inherently hierarchical. A scene comprises objects that can be recursively decomposed into meaningful parts at different levels of functional and spatial granularity. Modeling such coarse-to-fine semantics is essential for understanding both the global organization of a scene and the functional roles of its local components. Because valid decompositions vary in depth and intermediate structure, we formulate the task as recovering spatially nested object-to-part regions at comparable semantic granularity.

\begin{figure}[ht]
\centering
\includegraphics[width=0.8\linewidth]{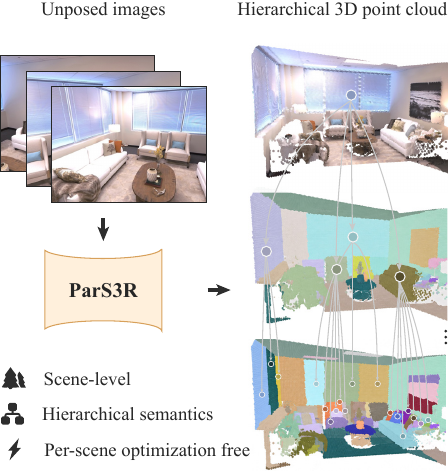}
\caption{Given unposed multi-view RGB images, ParS3R reconstructs scene-level geometry and dense object-to-part semantics without per-scene optimization.}
\label{fig:teaser}
\end{figure}

However, existing methods only partially meet this goal: scene-level hierarchical approaches typically require per-scene optimization~\cite{kim2024garfield,zhan2026hi} or assume access to pre-existing 3D geometry~\cite{shi2024part2object,liu2025partfield}. Recent visual geometry transformers~\cite{wang2024dust3r,wang2025vggt,lin2026da3} enable efficient and generalizable 3D reconstruction from multi-view RGB images, providing a promising foundation for bridging this gap. Nevertheless, extending feed-forward 3D geometry models to scene-level multi-granularity object-to-part reconstruction presents several challenges. \textbf{First,} geometry-centric features alone provide insufficient cues for hierarchical semantic prediction, as finer semantic levels increasingly depend on local appearance details. Moreover, jointly adapting the geometry and semantic representations may degrade the pretrained geometric features. \textbf{Second,} hierarchical semantic learning requires cross-view consistency within each semantic level and coarse-to-fine coherence across levels, whereas existing training schemes typically do not enforce both simultaneously. \textbf{Finally,} existing benchmarks either provide only single-level scene annotations~\cite{straub2019replica, behley2021semkitti} or evaluate object-to-part semantics only for individual objects~\cite{yang2024sampart3d, wang2025partnext}, leaving no unified benchmark for multi-granularity scene-level part reconstruction from images.

To address these challenges, we propose \textbf{ParS3R}~(Figure~\ref{fig:teaser}), a feed-forward framework for \underline{par}t-aware hierarchical \underline{s}emantic \underline{3}D \underline{r}econstruction. To improve part-level semantic discrimination, we introduce a geometry--appearance dual-stream representation that augments geometry-centric features with fine-grained appearance cues. We further develop a hierarchical contrastive training scheme tailored to feed-forward visual geometry models. The proposed scheme aligns view-inconsistent, multi-level supervision within a shared 3D space and structures the learned feature space according to annotated hierarchical proximity. In addition, we construct PartScene, a benchmark based on Tanks and Temples~\cite{Knapitsch2017tnt}, ScanNet++~\cite{yeshwanth2023scannet++}, and Replica~\cite{straub2019replica}. PartScene provides variable-depth object-to-part annotations for indoor and outdoor scenes, together with a standardized protocol for granularity-aligned 3D region evaluation. Extensive experiments demonstrate that ParS3R outperforms prior methods in multi-granularity region accuracy and cross-view 3D semantic coherence.

In summary, our contributions are as follows:

\begin{itemize}
    \item We propose ParS3R, a feed-forward framework that jointly reconstructs scene geometry and predicts hierarchical semantics at multiple granularities from multi-view RGB images.
    \item We introduce a geometry--appearance dual-stream representation that incorporates fine-grained appearance cues while preserving the pretrained geometric representation.
    \item We develop a hierarchical contrastive training scheme that aligns view-inconsistent, multi-level mask supervision in a shared 3D space and structures the learned features according to the scene hierarchy.
    \item We construct PartScene, a scene-level benchmark featuring indoor and outdoor scenes, variable-depth object-to-part annotations, and a standardized protocol for granularity-aligned 3D region evaluation.
\end{itemize}
\section{Related Work}

\subsection{Hierarchical Part-Aware 3D Understanding}

Scene-level methods model hierarchies explicitly~\cite{qin2024langsplat,liang2026supergseg,dai2025thgs,zhan2026hi}, with scale-conditioned fields~\cite{kim2024garfield,cen2025saga}, or with hierarchy-preserving features~\cite{ying2024omniseg3d,he2024ultrametric}. Others jointly optimize geometry and primitive decompositions~\cite{monnier2023dbw,gao2025partgs} or segment preconstructed point clouds~\cite{shi2024part2object,huang2024segment3d,takmaz2025search3d}. Object-level methods learn part representations on existing shapes~\cite{zhao2021point,liu2023partslip,yang2024sampart3d,deng2025geosam2,tang2025samesh,ma2025find,liu2025partfield,su2026s2am3d} or reconstruct and generate isolated objects~\cite{liu2024part123,liu2025singapo,chen2025partgen,yang2025omnipart,ding2026fullpart}. ParS3R recovers nested parts across an entire scene from unposed RGB images.

\subsection{Hierarchical 3D Segmentation Benchmarks}

Object benchmarks provide category-specific or hierarchical part labels~\cite{yi2016scalable,mo2019partnet,yang2024sampart3d,wang2025partnext}. Scene benchmarks annotate parts on preconstructed or synthetic indoor scenes~\cite{notchenko2022scan2part,halacheva2025articulate3d,huang2024segment3d}. PartScene evaluates joint recovery of geometry and variable-depth part hierarchies from unposed indoor and outdoor images.

\subsection{Feed-Forward Semantic 3D Reconstruction}

Visual geometry transformers recover geometry from unposed views~\cite{wang2024dust3r,leroy2024mast3r,cabon2025must3r,wang2025vggt,lin2026da3}. Semantic extensions use feature heads~\cite{fan2024lsm,chen2025sab3,guo2025wildseg3d,wei2025siu3r,gong2026ov3r,hu2026pe3r,zhou2026ff3r,gao2026vggts,qu2026segvggt}, instance fields~\cite{li2026iggt,koch2026unite}, query decoders~\cite{zust2025panst3r,barberteguy2026pano3d}, or semantic radiance and Gaussian fields~\cite{tian2025uniforward,li2025semanticsplat,wang2024gsemsplat,sun2026uni3r,liao2026unisem}. Most recover a single semantic granularity. ParS3R predicts nested regions with cross-view and cross-level consistency.
\section{Method}

\begin{figure*}[t]
\centering
\includegraphics[width=0.9\textwidth]{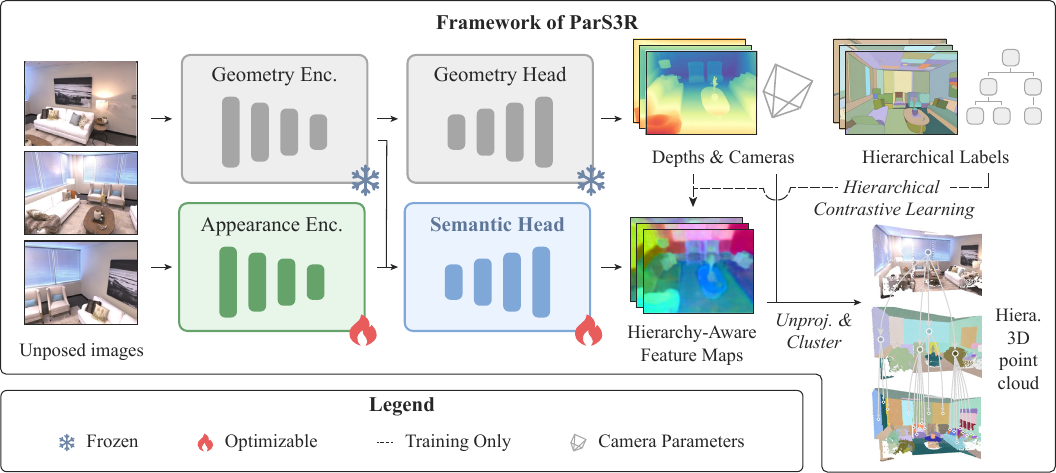}
\caption{Overview of ParS3R. Given unposed multi-view images, ParS3R jointly reconstructs scene geometry and predicts hierarchy-aware semantic features.}
\label{fig:method}
\end{figure*}

\subsection{Problem Formulation}

Given $N$ unposed RGB images
$\mathcal{I}=\{I_i\in\mathbb{R}^{H\times W\times 3}\}_{i=1}^{N}$
of a scene, ParS3R~(Figure~\ref{fig:method}) predicts camera parameters $\hat{\mathbf{c}}_i$,
depth maps $\hat{D}_i$, and dense semantic feature maps
$\hat{S}_i\in\mathbb{R}^{H\times W\times d}$ encoding view-consistent,
coarse-to-fine scene semantics:
\begin{equation}
\mathcal{F}_{\theta}(\mathcal{I})=
\left\{
\hat{\mathbf{c}}_i,\hat{D}_i,\hat{S}_i
\right\}_{i=1}^{N}.
\end{equation}

\subsection{Architecture of ParS3R}

\subsubsection{Geometry Encoder and Head.}

We adopt pretrained DA3~\cite{lin2026da3} as the geometry branch. Its encoder aggregates within- and cross-view information, while its heads predict depth, ray, and camera parameters. The entire branch remains frozen, and its intermediate features serve as stable structural priors for semantic prediction.

\subsubsection{Appearance Encoder.}

A convolutional encoder extracts four-scale appearance features, which are aligned with the corresponding geometry features and fused in the DPT-based semantic decoder. This multi-scale design provides local texture and boundary cues across resolutions for downstream hierarchical decoding.

\subsubsection{Hierarchy-Aware Semantic Head.}

At each scale, geometry and appearance features are projected
into a shared space, concatenated, and fused by a lightweight
convolutional adapter, preserving geometric priors while
injecting complementary appearance cues. A coarse-to-fine DPT
decoder then produces dense hierarchy-aware semantic features.
In this way, frozen geometry features anchor cross-view
structural consistency while complementary appearance cues
sharpen fine part boundaries.

\subsection{Training Schemes}
\label{sec:training}

\subsubsection{View-Specific Hierarchical Mask Construction.}

For each training image, we use SAM2~\cite{ravi2025sam} to
generate overlapping masks at multiple granularities. We
organize these masks into a view-specific rooted forest
according to spatial containment. Each connected component
represents an independent object hierarchy, where every
non-root mask is assigned a single containing parent and
nested masks define progressively finer descendants. Each
covered pixel is therefore associated with a root-to-terminal
path within its tree. Since the masks are generated
independently for individual views, the resulting forests lack
explicit cross-view correspondences and may contain
inconsistent parent--child relations, motivating the
consistency-aware supervision introduced next.

\subsubsection{Consistency-Aware Hierarchical Supervision.}
Because the view-specific forests are generated independently,
they provide neither cross-view correspondences nor
cross-view-consistent parent--child relationships. We therefore
align them in a shared 3D space using the depth maps and camera
parameters predicted by the frozen geometry branch.
Specifically, for a pixel $\mathbf{p}$ in view $i$, we first
back-project it into 3D and then reproject the resulting 3D
point into view $j$:
\begin{equation}
    \mathbf{x}_{i,\mathbf{p}}
    =
    \Pi_i^{-1}
    \left(
        \mathbf{p},
        \hat{D}_i(\mathbf{p});
        \hat{\mathbf{c}}_i
    \right),
    \qquad
    (\tilde{\mathbf{q}},\tilde d)
    =
    \Pi_j
    \left(
        \mathbf{x}_{i,\mathbf{p}};
        \hat{\mathbf{c}}_j
    \right).
\end{equation}
The two pixels are treated as observations of the same 3D
point if $\tilde{\mathbf q}$ lies within the image bounds of
view $j$ and
\begin{equation}
    \frac{\left|\hat D_j(\tilde{\mathbf q})-\tilde d\right|}
    {\hat D_j(\tilde{\mathbf q})}<\epsilon_d,
    \qquad \epsilon_d=0.05.
\end{equation}
For each group of depth-consistent observations, we collect
the corresponding root-to-terminal mask paths and establish
cross-view node correspondences according to their aggregated
3D supports. Overlapping views can repeat the same mask error, much as
sensors can supply correlated evidence~\cite{wang2020evidential}.
To avoid erroneous transitive merging, nodes are
consolidated only when their correspondences are mutually
compatible and the merge does not collapse an
ancestor--descendant pair from any view. Original
parent--child relations vote for candidate forest edges. For
each node, we retain only the highest-supported valid parent
edge, while self-loops, depth violations, and cycles are
discarded.

The resulting structure is a rooted forest
$\mathcal{F}=\{\mathcal{T}_k\}_{k=1}^{K}$. Within each tree,
every non-root node has exactly one parent and is reachable
from its unique root. Nodes without a valid parent are retained
as roots of separate trees. Prototypes and contrastive
triplets are constructed within individual trees $\mathcal{T}_k$.

\begin{figure*}[t]
\centering
\includegraphics[width=0.9\textwidth]{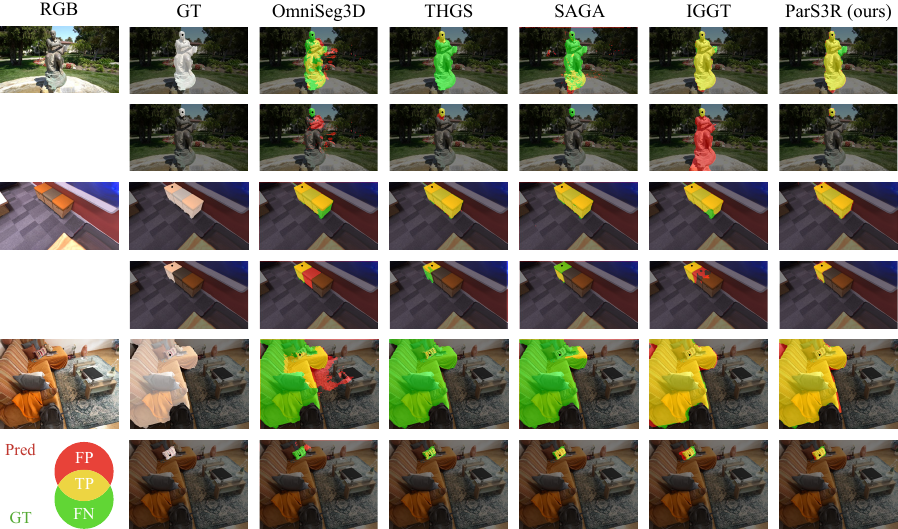}
\caption{Qualitative comparison at coarse and fine semantic granularity. Red, yellow, and green denote false-positive, true-positive, and false-negative regions, respectively.}
\label{fig:compare}
\end{figure*}

\subsubsection{Hierarchical Prototypical Triplet Learning.}

Let the consolidated hierarchy be a rooted forest
$\mathcal{F}=\{\mathcal{T}_k\}_{k=1}^{K}$, where each tree
represents an independent object hierarchy. We construct
prototype triplets over terminal nodes within the same tree to
preserve region identity and hierarchical proximity.

For each eligible anchor node $u$, we partition its supporting
observations $\Omega_u$ into two non-empty, disjoint subsets
$\Omega_u^a$ and $\Omega_u^p$, sampled from different views
whenever possible, and compute
\begin{equation}
    \mathbf{p}_u^r
    =
    \operatorname{norm}
    \left(
        \frac{1}{|\Omega_u^r|}
        \sum_{q\in\Omega_u^r}\mathbf{z}_q
    \right),
    \qquad r\in\{a,p\},
    \label{eq:prototype}
\end{equation}
where $\mathbf{z}_q$ is the $\ell_2$-normalized feature of
observation $q$. Nodes that cannot provide two non-empty
subsets are excluded as anchors. For a negative terminal node
$v\neq u$, its prototype $\mathbf{p}_v$ is computed from all
valid observations in $\Omega_v$.

For terminal nodes $u,v\in\mathcal{T}_k$, we define their
hierarchical distance as
\begin{equation}
    d_{\mathcal{T}_k}(u,v)
    =
    \operatorname{depth}(u)+\operatorname{depth}(v)
    -
    2\operatorname{depth}
    \bigl(\operatorname{LCA}(u,v)\bigr),
    \label{eq:tree_distance}
\end{equation}
where depth and LCA are defined with respect to
$\mathcal{T}_k$.

For each valid triplet
$x=(\mathbf{p}_u^a,\mathbf{p}_u^p,\mathbf{p}_v)
\in\mathcal{R}$, where $u$ and $v$ belong to the same tree and $s(\cdot,\cdot)$ denotes cosine similarity, we
define
$s_x^+=s(\mathbf{p}_u^a,\mathbf{p}_u^p)$,
$s_x^-=s(\mathbf{p}_u^a,\mathbf{p}_v)$, and
\begin{equation}
    m_x
    =
    m_0+
    \alpha
    \frac{d_{\mathcal{T}_k}(u,v)}
         {D_{\mathcal{T}_k}},
\end{equation}
where $D_{\mathcal{T}_k}$ is the diameter of the corresponding
tree. Trees with $D_{\mathcal{T}_k}=0$ or without a valid
anchor--negative pair do not contribute triplets. The semantic
loss is
\begin{equation}
    \mathcal{L}_{\mathrm{sem}}
    =
    \frac{1}{|\mathcal{R}|}
    \sum_{x\in\mathcal{R}}
    \log
    \left[
        1+
        \exp
        \left(
            \frac{s_x^{-}-s_x^{+}+m_x}{\tau}
        \right)
    \right],
    \label{eq:hierarchical_triplet_loss}
\end{equation}
which is evaluated only when $\mathcal{R}\neq\varnothing$.
We sample negative terminal nodes at different hierarchical
distances within the anchor's tree, prioritizing semi-hard
negatives. By scaling the margin $m_x$ with normalized tree
distance over multi-view region prototypes, this objective maps
discrete hierarchy proximity into angular feature distances,
keeping sibling parts closer than distant branches to support
agglomerative clustering.

During training, the geometry encoder and geometry head remain
frozen, while the remaining modules are optimized using
$\mathcal{L}=\mathcal{L}_{\mathrm{sem}}$. The model learns dense
features whose similarities encode region membership and
within-object hierarchical proximity.

\subsection{Hierarchical Clustering}

Inspired by PartField~\cite{liu2025partfield}, we recover part decompositions at multiple levels of granularity by hierarchically clustering the predicted semantic features. PartField performs agglomerative clustering over mesh faces using connectivity defined by face adjacency; however, such connectivity is unavailable for unstructured scene point clouds. We therefore voxelize the back-projected features per view to promote local spatial smoothness and apply HDBSCAN~\cite{mcinnes2017hdbscan} jointly across views to obtain spatially coherent fine-grained clusters. HDBSCAN noise points are excluded from cluster prototypes and remain unlabeled. Our hierarchical prototypical triplet loss structures the learned feature space according to both semantic similarity and hierarchical proximity, enabling the construction of a reliable $k$-nearest-neighbor graph over cluster prototypes as a substitute for mesh connectivity. We then apply connectivity-constrained average-linkage agglomerative clustering and cut the resulting dendrogram at multiple levels to obtain nested part masks from fine to coarse. Figure~\ref{fig:teaser} shows qualitative results of the resulting hierarchical segmentation, with additional results provided in the supplementary material.

\subsection{The PartScene Benchmark}

\textbf{PartScene} evaluates the recovery of scene geometry and object-to-part hierarchies from unposed multi-view images.

\subsubsection{Data Collection.}

PartScene is constructed from ScanNet++~\cite{yeshwanth2023scannet++},
Replica~\cite{straub2019replica}, and Tanks and
Temples~\cite{Knapitsch2017tnt}, comprising 50 indoor and
outdoor scenes. ScanNet++ contributes 26 scenes with 1,039
nodes and 767 leaves, Replica 17 scenes with 1,644 nodes and
1,190 leaves, and Tanks and Temples 7 scenes with 497
nodes and 330 leaves. Their median/maximum hierarchy depths
are $3/6$, $3/6$, and $5/7$, respectively. We select scenes
with high-quality reference geometry and sufficient multi-view
coverage, yielding 3,180 nodes and 2,287 leaves in total.
The complete scene list and per-scene statistics are provided
in the supplementary material.

\subsubsection{Hierarchical Annotation.}

Two annotators build a variable-depth, class-agnostic hierarchy for each scene, adapting the object-level annotation principles of PartNeXt~\cite{wang2025partnext}. A third annotator reviews it independently. The supplementary material reports the annotation guidelines, quality-control procedure, and inter-annotator agreement.

\subsubsection{Evaluation.}

We sample equal numbers of points per annotated leaf, retain queries visible in at least two input views, and fix one visible-view pair per query across methods. Each method is sampled at 20 granularity settings. After Umeyama Sim(3) alignment~\cite{umeyama1991umeyama}, we match voxelized regions one-to-one by 3D IoU within normalized depth ranges using Hungarian assignment. Coarse, Medium, and Fine use one representative per valid path and range. Overall uses all distinct path regions, pooling their coverage-weighted IoUs after matching within each range. Unmatched ground-truth regions score zero, and dataset scores weight scenes equally.
\section{Experiments}

\newcommand{\score}[1]{\makebox[1.65em][r]{#1}}
\newcommand{\scores}[4]{%
    \score{#1}\,/\,%
    \score{#2}\,/\,%
    \score{#3}\,/\,%
    \score{#4}}
\newcommand{\bscores}[4]{\textbf{\scores{#1}{#2}{#3}{#4}}}

\begin{table*}[t]
    \centering
    \setlength{\tabcolsep}{1mm}

    \begin{tabular}{llcccc}
        \toprule
        \textbf{Dataset}
        & \textbf{Method}
        & \textbf{8 views}
        & \textbf{16 views}
        & \textbf{32 views}
        & \textbf{64 views} \\
        \midrule

        \multirow{5}{*}{ScanNet++}
        & OmniSeg3D
        & \scores{11.4}{10.9}{15.5}{14.4}
        & \scores{9.8}{9.6}{17.7}{15.0}
        & \scores{10.1}{10.3}{16.3}{14.3}
        & \scores{11.7}{12.2}{14.6}{13.8} \\
        & THGS
        & \scores{5.5}{5.2}{6.0}{5.6}
        & \scores{6.1}{5.6}{6.4}{6.1}
        & \scores{6.4}{7.5}{7.6}{7.1}
        & \scores{7.2}{6.1}{7.7}{7.2} \\

        & SAGA
        & \scores{5.1}{9.2}{15.1}{13.5}
        & \scores{7.4}{8.3}{19.3}{15.6}
        & \scores{10.5}{16.7}{34.6}{28.6}
        & \scores{11.2}{19.2}{23.0}{21.7} \\
        & IGGT
        & \scores{53.5}{52.4}{40.7}{44.6}
        & \scores{64.4}{61.8}{49.7}{53.7}
        & \scores{60.9}{60.3}{53.3}{55.6}
        & OOM \\
        & ParS3R (Ours)
        & \bscores{68.9}{86.1}{84.2}{74.6}
        & \bscores{71.6}{87.4}{85.2}{76.9}
        & \bscores{71.0}{86.1}{83.8}{76.0}
        & \bscores{80.3}{80.6}{80.5}{80.4} \\

        \midrule

        \multirow{5}{*}{Replica}
        & OmniSeg3D
        & \scores{14.7}{16.6}{16.9}{15.9}
        & \scores{23.9}{28.7}{21.0}{25.6}
        & \scores{29.8}{37.9}{22.6}{32.3}
        & \scores{31.4}{40.6}{27.9}{35.0} \\
        & THGS
        & \scores{29.2}{34.4}{21.5}{30.4}
        & \scores{32.7}{36.6}{22.8}{33.0}
        & \scores{34.6}{38.4}{22.7}{34.5}
        & \scores{35.7}{37.7}{20.6}{34.4} \\

        & SAGA
        & \scores{12.6}{19.0}{6.7}{14.6}
        & \scores{27.9}{38.2}{44.6}{34.7}
        & \scores{30.2}{42.7}{45.2}{37.8}
        & \scores{32.2}{47.5}{56.7}{42.3} \\
        & IGGT
        & \scores{53.4}{45.3}{29.4}{46.2}
        & \scores{54.1}{43.8}{25.7}{45.0}
        & \scores{51.2}{41.6}{29.4}{43.7}
        & OOM \\
        & ParS3R (Ours)
        & \bscores{60.5}{69.3}{82.2}{67.6}
        & \bscores{60.7}{76.5}{82.7}{71.0}
        & \bscores{61.2}{75.2}{84.0}{70.8}
        & \bscores{63.1}{81.2}{84.0}{74.2} \\

        \midrule

        \multirow{5}{*}{T\&T}
        & OmniSeg3D
        & \scores{9.7}{10.7}{23.6}{15.9}
        & \scores{18.9}{20.1}{30.2}{24.1}
        & \scores{21.8}{22.5}{25.3}{23.6}
        & \scores{22.4}{24.2}{29.9}{26.4} \\
        & THGS
        & \scores{6.2}{6.2}{7.5}{6.4}
        & \scores{6.9}{6.6}{7.9}{6.9}
        & \scores{7.4}{6.9}{7.9}{7.3}
        & \scores{7.6}{6.8}{7.2}{7.2} \\
        & SAGA
        & \scores{6.6}{8.0}{14.0}{10.7}
        & \scores{10.9}{12.5}{14.9}{13.6}
        & \scores{12.2}{13.0}{12.7}{12.9}
        & \scores{16.2}{18.0}{6.4}{15.1} \\
        & IGGT
        & \scores{32.4}{21.4}{14.5}{18.7}
        & \scores{30.1}{18.6}{11.0}{15.6}
        & \scores{29.1}{19.4}{9.7}{15.5}
        & OOM \\
        & ParS3R (Ours)
        & \bscores{41.5}{51.2}{49.2}{50.4}
        & \bscores{46.5}{59.0}{46.9}{54.2}
        & \bscores{44.3}{59.9}{64.5}{61.7}
        & \bscores{60.6}{73.3}{72.3}{72.9} \\

        \bottomrule
    \end{tabular}

    \caption{Quantitative comparison under varying numbers of input views. Each entry reports Coarse / Medium / Fine / Overall 3D mIoU (\%), where the first three levels are defined by normalized hierarchy depth and Overall jointly evaluates all levels.}
    \label{tab:main_exp}
\end{table*}
\begin{figure}[t]
\centering
\includegraphics[width=0.9\linewidth]{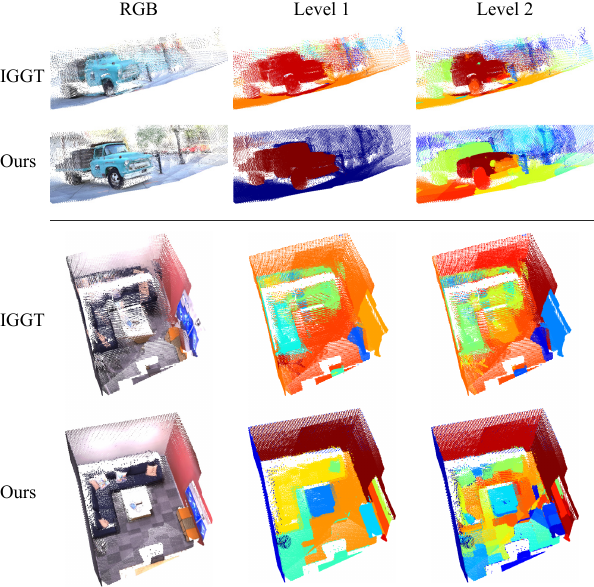}
\caption{3D comparison with IGGT at two hierarchy levels. ParS3R yields more coherent coarse-to-fine decompositions.}
\label{fig:compare3d}
\end{figure}

\begin{table*}[t]
    \centering

    \begin{tabular}{lccc}
        \toprule
        \textbf{Method}
        & \textbf{ScanNet++}
        & \textbf{Replica}
        & \textbf{T\&T} \\
        \midrule

        DA3 + DINOv3
        & \scores{27.8}{33.0}{69.6}{57.4}
        & \scores{26.6}{30.0}{75.0}{37.7}
        & \scores{3.1}{3.5}{12.9}{8.2} \\

        DA3 + LSeg
        & \scores{28.7}{33.9}{24.2}{27.4}
        & \scores{25.2}{30.6}{33.3}{29.0}
        & \scores{3.4}{3.7}{4.7}{4.2} \\

        ParS3R (Ours)
        & \bscores{73.0}{85.1}{83.4}{77.0}
        & \bscores{61.4}{75.6}{83.2}{70.9}
        & \bscores{48.2}{60.9}{58.2}{59.8} \\
        \bottomrule
    \end{tabular}

    \caption{Comparison of semantic feature compositions. Results are averaged over 8, 16, 32, and 64 input views. Each entry reports Coarse / Medium / Fine / Overall 3D mIoU (\%).}
    \label{tab:comapre_compose}
\end{table*}

\subsection{Implementation Details}

We train ParS3R on ScanNet and DL3DV~\cite{dai2017scannet,ling2024dl3dv}, sampling 8--12 views per scene and resizing them to $504{\times}504$. The DA3-GIANT geometry encoder and head remain frozen, while the appearance encoder and semantic head predict 16-dimensional features. We use $\epsilon_d=0.05$, $m_0=0.1$, $\alpha=0.2$, and $\tau=0.1$. Following VGGT-$\Omega$~\cite{wang2026vggtomega}, we train for 10,000 steps using AdamW with a peak learning rate of $2{\times}10^{-4}$, 5\% linear warm-up, cosine decay, a per-GPU batch size of 1, and 16-step gradient accumulation. Clustering uses a voxel size of 0.002, HDBSCAN with $\epsilon=0.005$, 50 minimum samples, and a minimum cluster size of 500, followed by a 10-NN prototype graph. Training takes approximately four days on four custom 48-GB RTX 4090 GPUs; further details are provided in the supplementary material.

\subsection{Baselines and Metrics}

We evaluate OmniSeg3D~\cite{ying2024omniseg3d}, SAGA~\cite{cen2025saga}, THGS~\cite{dai2025thgs}, and IGGT~\cite{li2026iggt} using their official settings and native outputs with deterministic scene-scale conversion. DA3 + DINOv3~\cite{simeoni2025dinov3} and DA3 + LSeg~\cite{li2022lseg} share the same DA3 geometry and clustering pipeline to compare semantic representations directly.

Across the three sources, the 26 ScanNet++ scenes are drawn from the official semantic validation split (disjoint from DA3's training split), Replica evaluates hierarchical semantics with an in-domain DA3 geometry prior, and T\&T evaluates the full reconstruction and segmentation pipeline on outdoor scenes.

\newcommand{\addunit}[2]{%
    \def\tempvalue{#1}%
    \def\dashvalue{-}%
    \ifx\tempvalue\dashvalue
        --%
    \else
        \ensuremath{#1\,\mathrm{#2}}%
    \fi
}

\newcommand{\secs}[1]{\addunit{#1}{s}}
\newcommand{\mins}[1]{\addunit{#1}{min}}

\newcommand{\runtime}[6]{%
    #1
    & \secs{#2}
    & \mins{#3}
    & \secs{#4}
    & \secs{#5}
    & \mins{#6}%
}

\begin{table}[t]
    \centering
    \setlength{\tabcolsep}{1mm}
    \begin{tabular}{lcccrr}
        \toprule
        Method
        & SfM
        & Optim.
        & Infer.
        & Post.
        & Total \\
        \midrule
        \runtime{OmniSeg3D}{3.1}{23}{-}{20.5}{23.4}\\
        \runtime{THGS}{3.1}{7}{-}{45.6}{7.8}\\
        \runtime{SAGA}{3.1}{10}{-}{38.5}{10.7}\\
        \runtime{IGGT}{-}{-}{1.2}{123.6}{2.1}\\
        \runtime{ParS3R (Ours)}{-}{-}{2.7}{21.2}{0.4}\\
        \bottomrule
    \end{tabular}
    \caption{Runtime comparison using 10 input views. “Post.” denotes post-processing time, “Optim.” denotes per-scene optimization time, and “Total” denotes the complete processing time.}
    \label{tab:runtime}
\end{table}
\begin{table}[t]
    \centering
    \setlength{\tabcolsep}{1mm}
    \begin{tabular}{lccccccc}
        \toprule
        Input frames
        & 8 & 16 & 32 & 40 & 80 & 120 & 160 \\
        \midrule
        IGGT (1.29B)
        & 14.6 & 22.8 & 38.8 & -- & -- & -- & -- \\
        Ours (1.23B)
        & 10.4 & 11.7 & 14.3 & 15.7 & 23.8 & 32.8 & 41.9 \\
        \bottomrule
    \end{tabular}
    \caption{Peak GPU memory (GB) at $504\times504$ resolution on a 48-GB RTX 4090.}
    \label{tab:memory}
\end{table}
\begin{table}[t]
    \centering
    \setlength{\tabcolsep}{1mm}
    \begin{tabular}{lcc}
        \toprule
        Variant
        & 3D mIoU (\%) $\uparrow$
        & VC $\uparrow$ \\
        \midrule

        \multicolumn{3}{@{}l}{\textit{Input of the semantic head}} \\
        Appearance only
        & 50.6 / 67.8 / 73.5 / 62.1
        & 0.62 \\
        Geometry only
        & 57.2 / 72.6 / 70.8 / 66.3
        & 0.72 \\

        \midrule
        \multicolumn{3}{@{}l}{\textit{Training with inconsistent masks}} \\
        Flat supervision
        & 49.8 / 63.7 / 67.0 / 59.0
        & 0.55 \\
        Per-view supervision
        & 52.4 / 67.1 / 68.3 / 61.7
        & 0.66 \\

        \midrule
        Full model
        & \textbf{59.1 / 76.5 / 79.2 / 71.1}
        & \textbf{0.81} \\
        \bottomrule
    \end{tabular}
    \caption{Ablation results with 16 input views across all 50 PartScene scenes. Values denote Coarse / Medium / Fine / Overall 3D mIoU (\%); VC denotes mean feature cosine similarity at cross-view 3D correspondences.}
    \label{tab:ablation}
\end{table}
\begin{table}[t]
    \centering
    \setlength{\tabcolsep}{1mm}
    \begin{tabular}{llcccc}
        \toprule
        Stage & Metric & Coarse & Medium & Fine & All \\
        \midrule

        \multirow{3}{*}{Early}
        & median cosine
        & -0.30 & -0.39 & -0.38 & -0.36 \\
        & conflict ratio (\%)
        & 81.6 & 81.2 & 88.2 & 83.7 \\
        & grad. norm ratio
        & 0.96 & 0.91 & 0.93 & 0.94 \\
        \midrule

        \multirow{3}{*}{Middle}
        & median cosine
        & -0.13 & -0.20 & -0.16 & -0.16 \\
        & conflict ratio (\%)
        & 83.0 & 89.1 & 87.4 & 86.5 \\
        & grad. norm ratio
        & 0.95 & 0.91 & 1.00 & 0.95 \\
        \midrule

        \multirow{3}{*}{Late}
        & median cosine
        & -0.13 & -0.18 & -0.14 & -0.16 \\
        & conflict ratio (\%)
        & 87.3 & 83.7 & 87.8 & 86.3 \\
        & grad. norm ratio
        & 1.03 & 0.99 & 0.93 & 0.98 \\
        \bottomrule
    \end{tabular}
    \caption{Gradient conflicts between semantic and geometry objectives on the shared backbone across training stages and semantic levels. ``grad. norm ratio'' denotes the ratio of geometry to semantic gradient norms.}
    \label{tab:gradient}
\end{table}
\subsection{Comparisons}

\subsubsection{Quantitative Comparison.}

Table~\ref{tab:main_exp} shows that ParS3R leads across all datasets, view settings, and semantic levels. With 16 views, it improves Overall mIoU over the strongest baseline by 23.2, 26.0, and 30.1 points on ScanNet++, Replica, and T\&T, respectively. Using identical DA3 geometry and clustering, it outperforms DINOv3 and LSeg by 19.6--55.6 points (Table~\ref{tab:comapre_compose}). In Table~\ref{tab:comapre_compose}, DINOv3 achieves reasonable indoor Fine mIoU (69.6--75.0\%) from local textures but drops sharply at Coarse/Medium levels (26.6--33.0\%) due to weak object grouping, whereas LSeg over-smooths fine part boundaries (4.7--33.3\% Fine) and both degrade severely on outdoor T\&T scenes (4.2--8.2\% Overall). Results are means over three runs, with standard deviations below 0.5 points.

\subsubsection{Qualitative Comparison.}

Figures~\ref{fig:compare} and~\ref{fig:compare3d}
show that scene-specific methods produce fragmented regions
or cross-surface leakage, while IGGT often merges fine parts
with their parent entities. ParS3R instead preserves coherent
coarse regions and separates constituent parts more accurately.

\subsubsection{Hierarchy Recovery.}

\begin{table}[t]
    \centering
    \setlength{\tabcolsep}{1.8mm}
    \begin{tabular}{lcc}
        \toprule
        Method
        & Ancestor F1 (\%) $\uparrow$
        & Node F1 (\%) $\uparrow$ \\
        \midrule
        OmniSeg3D\textsuperscript{*} & 3.81 & 8.33 \\
        THGS (native) & 19.33 & 1.58 \\
        IGGT\textsuperscript{*} & 16.43 & 16.18 \\
        ParS3R (Ours) & \textbf{23.47} & \textbf{24.61} \\
        \bottomrule
    \end{tabular}
    \caption{Hierarchy recovery across all 50 PartScene scenes ($0.20$\,m voxel grid, 3D IoU threshold $0.25$, excluding scene roots and self-pairs). \textsuperscript{*} denotes methods evaluated with the shared hierarchy decoder.}
    \label{tab:hierarchy}
\end{table}

Across all 50 PartScene scenes, we match nodes globally by 3D IoU (threshold $0.25$ on a $0.20$\,m voxel grid) without using ground-truth ancestry, where Ancestor F1 excludes scene roots and self-pairs. As shown in Table~\ref{tab:hierarchy}, ParS3R achieves the highest Ancestor F1 (23.47\%) and Node F1 (24.61\%), outperforming native THGS and shared-decoder baselines.

\subsubsection{Runtime and Memory.}

Tables~\ref{tab:runtime} and~\ref{tab:memory} show that ParS3R avoids SfM and per-scene optimization, substantially reducing runtime and memory while supporting more input views than prior methods. DA3 + DINOv3 and DA3 + LSeg use the same post-processing pipeline as ParS3R, with forward-pass times of 3.4\,s and 3.8\,s, respectively, and identical post-processing time.

\subsection{Ablation Study}

We validate the design choices of ParS3R across all 50 PartScene scenes using 16 input views. 

\begin{figure}[t]
\centering
\includegraphics[width=0.9\linewidth]{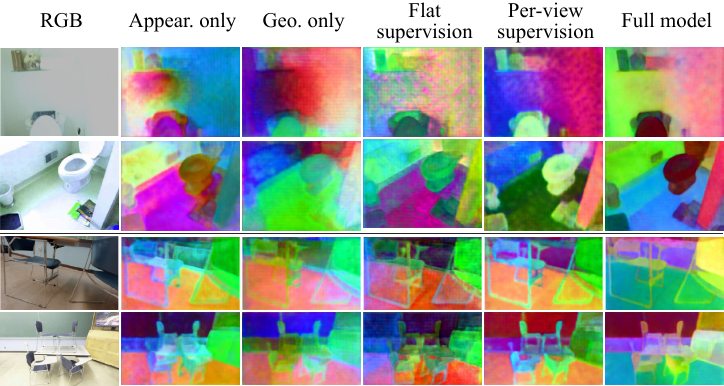}
\caption{PCA visualization of semantic features for different ablations. All feature maps are visualized using the same PCA basis and RGB normalization range.}
\label{fig:ablation}
\end{figure}

\subsubsection{Geometry--Appearance Representation.}

Appearance-only features fragment large surfaces under texture and illumination changes, whereas geometry-only features oversmooth small-object and part boundaries (Figure~\ref{fig:ablation}). Fusion combines structural consistency with local appearance cues, yielding the best Medium- and Fine-level results in Table~\ref{tab:ablation}. Specifically, geometry favors Coarse stability (57.2 vs.\ 50.6\%) while appearance sharpens Fine boundaries (73.5 vs.\ 70.8\%), and fusion improves both alongside cross-view consistency (VC; 0.81 vs.\ 0.62/0.72).

\subsubsection{Hierarchical Contrastive Supervision.}

Flat supervision ignores hierarchical relations, while per-view supervision remains cross-view inconsistent. Shared-3D consolidation raises Overall mIoU from 61.7 to 71.1, Fine-level mIoU by 10.9 points, and VC from 0.66 to 0.81 (vs.\ 0.55 for flat supervision), validating joint cross-view and cross-level alignment.

\subsubsection{Gradient Conflict Analysis.}

As shown in Table~\ref{tab:gradient}, directional conflicts between semantic and geometry gradients on the shared backbone persist throughout training. The aggregated median cosine similarity remains negative ($-0.36$ to $-0.16$), with conflict ratios of $83.7$--$86.5\%$. Across semantic levels, conflict ratios remain high ($81.2$--$89.1\%$), whereas geometry-to-semantic gradient-norm ratios stay near one ($0.91$--$1.03$), indicating primarily directional conflict and supporting the frozen geometry branch.
\section{Conclusion}

We presented ParS3R, a feed-forward framework for jointly reconstructing scene geometry and object-to-part hierarchical semantics from unposed multi-view images, together with PartScene, an indoor--outdoor benchmark for scene-level hierarchical reconstruction. Experiments demonstrate that ParS3R consistently outperforms both scene-specific and feed-forward baselines without requiring per-scene optimization. Future work will explore tighter coupling between geometric and semantic estimation to improve robustness under geometric uncertainty, alongside open-vocabulary hierarchies and more efficient hierarchical decoding.

\section*{Acknowledgments}
This work was supported by the Qingdao Science and Technology for the People Demonstration Project (No.~\mbox{25-1-5-smjk-18-nsh}),
the Hexagon Joint Funds of Qingdao Natural Science Foundation (No.~\mbox{26-8-2-zrj-12-jch}),
and the National Natural Science Foundation of China (No.~62072020).

{
    \small
    \bibliography{aaai2027}

@inproceedings{su2025ova,
    author    = {Su, Heng and Xie, Mengying and Cao, Nieqing and Ding, Yan and Shao, Beichen and Long, Xianlei and Gu, Fuqiang and Chen, Chao},
    title     = {OVA-Fields: Weakly Supervised Open-Vocabulary Affordance Fields for Robot Operational Part Detection},
    booktitle = {Proc. {IEEE/CVF} {ICCV}},
    year      = {2025},
    pages     = {6385-6395}
}

@article{wang2025rise,
  title = {{RISE-Editing}: Rotation-Invariant Neural Point Fields with Interactive Segmentation for Fine-Grained and Efficient Editing},
  journal = {Neural Networks},
  volume = {187},
  pages = {107304},
  year = {2025},
  issn = {0893-6080},
  author = {Yuze Wang and Junyi Wang and Chen Wang and Yue Qi}
}

@article{wang2026malegs,
  author={Wang, Yuze and Wang, Junyi and Qi, Yue},
  journal={IEEE Transactions on Visualization and Computer Graphics}, 
  title={Taking Language Embedded 3D Gaussian Splatting into the Wild}, 
  year={2026},
  volume={32},
  number={5},
  pages={3114-3124}
}

@inproceedings{li2022lseg,
  title={Language-driven Semantic Segmentation},
  author={Boyi Li and Kilian Q Weinberger and Serge Belongie and Vladlen Koltun and Rene Ranftl},
  booktitle={Proc. {ICLR}},
  year={2022}
}

@misc{simeoni2025dinov3,
      title={DINOv3}, 
      author={Oriane Simeoni and Huy V. Vo and Maximilian Seitzer and others},
      year={2025},
      eprint={2508.10104},
      archivePrefix={arXiv},
      primaryClass={cs.CV},
      url={https://arxiv.org/abs/2508.10104}, 
}

@inproceedings{ravi2025sam,
  title={{SAM2}: Segment Anything in Images and Videos},
  author={Ravi, Nikhila and Gabeur, Valentin and Hu, Yuan-Ting and others},
  booktitle={International Conference on Learning Representations},
  volume={2025},
  pages={28085--28128},
  year={2025}
}

@article{yi2016scalable,
  title={A Scalable Active Framework for Region Annotation in 3D Shape Collections},
  author={Yi, Li and Kim, Vladimir G and Ceylan, Duygu and others},
  journal={ACM Transactions on Graphics (ToG)},
  volume={35},
  number={6},
  pages={1--12},
  year={2016},
  publisher={ACM New York, NY, USA}
}

@inproceedings{dai2017scannet,
  title={{ScanNet}: Richly-Annotated 3D Reconstructions of Indoor Scenes},
  author={Dai, Angela and Chang, Angel X and Savva, Manolis and Halber, Maciej and Funkhouser, Thomas and Nie{\ss}ner, Matthias},
  booktitle={Proc. {IEEE} {CVPR}},
  pages={5828--5839},
  year={2017}
}

@article{Knapitsch2017tnt,
    author    = {Arno Knapitsch and Jaesik Park and Qian-Yi Zhou and Vladlen Koltun},
    title     = {Tanks and Temples: Benchmarking Large-Scale Scene Reconstruction},
    journal   = {ACM Transactions on Graphics},
    volume    = {36},
    number    = {4},
    year      = {2017},
}

@misc{straub2019replica,
      title={The Replica Dataset: A Digital Replica of Indoor Spaces}, 
      author={Julian Straub and Thomas Whelan and Lingni Ma and Yufan Chen and others},
      year={2019},
      eprint={1906.05797},
      archivePrefix={arXiv},
      primaryClass={cs.CV}
}

@inproceedings{mo2019partnet,
  title={PartNet: A Large-Scale Benchmark for Fine-grained and Hierarchical Part-Level 3D Object Understanding},
  author={Mo, Kaichun and Zhu, Shilin and Chang, Angel X and others},
  booktitle={Proc. {IEEE/CVF} {CVPR}},
  pages={909--918},
  year={2019}
}

@article{behley2021semkitti,
  title={Towards 3D LiDAR-Based Semantic Scene Understanding of 3D Point Cloud Sequences: The SemanticKITTI Dataset},
  author={Behley, Jens and Garbade, Martin and Milioto, Andres and others},
  journal={The International Journal of Robotics Research},
  volume={40},
  number={8-9},
  pages={959--967},
  year={2021}
}

@inproceedings{notchenko2022scan2part,
   title={Scan2Part: Fine-Grained and Hierarchical Part-Level Understanding of Real-World 3D Scans},
   booktitle={Proceedings of the 17th International Joint Conference on Computer Vision, Imaging and Computer Graphics Theory and Applications},
   author={Notchenko, Alexandr and Ishimtsev, Vladislav and Artemov, Alexey and others},
   year={2022},
   pages={711–722}
}

@inproceedings{yeshwanth2023scannet++,
  title={{ScanNet++}: A High-Fidelity Dataset of 3D Indoor Scenes},
  author={Yeshwanth, Chandan and Liu, Yueh-Cheng and Nie{\ss}ner, Matthias and Dai, Angela},
  booktitle={Proc. {IEEE/CVF} {ICCV}},
  pages={12--22},
  year={2023}
}

@inproceedings{ling2024dl3dv,
  title={DL3DV-10K: A Large-Scale Scene Dataset for Deep Learning-Based 3D Vision},
  author={Ling, Lu and Sheng, Yichen and Tu, Zhi and others},
  booktitle={Proc. {IEEE/CVF} {CVPR}},
  pages={22160--22169},
  year={2024}
}

@inproceedings{halacheva2025articulate3d,
  title={Articulate3D: Holistic Understanding of 3D Scenes as Universal Scene Description},
  author={Halacheva, Anna-Maria and Miao, Yang and Zaech, Jan-Nico and others},
  booktitle={Proc. {IEEE/CVF} {ICCV}},
  pages={5633--5644},
  year={2025}
}

@inproceedings{wang2025partnext,
  author = {Wang, Penghao and He, Yiyang and Lv, Xin and others},
  booktitle = {Proc. {NeurIPS}},
  pages = {},
  title = {{PartNeXt}: A Next-Generation Dataset for Fine-Grained and Hierarchical 3D Part Understanding},
  volume = {38},
  year = {2025}
}

@inproceedings{liu2024part123,
  title={Part123: Part-aware 3D Reconstruction from a Single-View Image},
  author={Liu, Anran and Lin, Cheng and Liu, Yuan and others},
  booktitle={ACM SIGGRAPH 2024 Conference Papers},
  pages={1--12},
  year={2024}
}

@inproceedings{liu2025singapo,
    title={{SINGAPO}: Single Image Controlled Generation of Articulated Parts in Objects},
    author={Jiayi Liu and Denys Iliash and Angel X Chang and Manolis Savva and Ali Mahdavi Amiri},
    booktitle={The Thirteenth International Conference on Learning Representations},
    year={2025}
}

@INPROCEEDINGS{chen2025partgen,
  author={Chen, Minghao and Shapovalov, Roman and Laina, Iro and Monnier, Tom and Wang, Jianyuan and Novotny, David and Vedaldi, Andrea},
  booktitle={Proc. {IEEE/CVF} {CVPR}}, 
  title={PartGen: Part-Level 3D Generation and Reconstruction with Multi-View Diffusion Models}, 
  year={2025},
  volume={},
  number={},
  pages={5881-5892}
}

@inproceedings{yang2025omnipart,
    author = {Yang, Yunhan and Zhou, Yufan and Guo, Yuan-Chen and others},
    title = {OmniPart: Part-Aware 3D Generation with Semantic Decoupling and Structural Cohesion},
    year = {2025},
    isbn = {9798400721373},
    booktitle = {Proceedings of the SIGGRAPH Asia 2025 Conference Papers},
    articleno = {59},
    numpages = {12},
    location = {
    },
    series = {SA Conference Papers '25}
}

@inproceedings{ding2026fullpart,
    title={FullPart: Generating each 3D Part at Full Resolution},
    author={Lihe Ding and Shaocong Dong and Yaokun Li and others},
    booktitle={Proc. {ICLR}},
    year={2026}
}

@inproceedings{zhao2021point,
  title={Point Transformer},
  author={Zhao, Hengshuang and Jiang, Li and Jia, Jiaya and Torr, Philip HS and Koltun, Vladlen},
  booktitle={Proc. {IEEE/CVF} {ICCV}},
  pages={16259--16268},
  year={2021}
}

@inproceedings{liu2023partslip,
  title={{PartSLIP}: Low-Shot Part Segmentation for 3D Point Clouds via Pretrained Image-Language Models},
  author={Liu, Minghua and Zhu, Yinhao and Cai, Hong and others},
  booktitle={Proc. {IEEE/CVF} {CVPR}},
  pages={21736--21746},
  year={2023}
}

@misc{yang2024sampart3d,
  title={{SAMPart3D}: Segment Any Part in 3D Objects},
  author={Yang, Yunhan and Huang, Yukun and Guo, Yuan-Chen and Lu, Liangjun and Wu, Xiaoyang and Lam, Edmund Y and Cao, Yan-Pei and Liu, Xihui},
      year={2024},
      eprint={2411.07184},
      archivePrefix={arXiv},
      primaryClass={cs.CV},
      url={https://arxiv.org/abs/2411.07184}, 
}

@misc{tang2025samesh,
      title={Segment Any Mesh}, 
      author={George Tang and William Zhao and Logan Ford and David Benhaim and Paul Zhang},
      year={2025},
      eprint={2408.13679},
      archivePrefix={arXiv},
      primaryClass={cs.CV},
      url={https://arxiv.org/abs/2408.13679}, 
}

@inproceedings{ma2025find,
  title={Find Any Part in 3D},
  author={Ma, Ziqi and Yue, Yisong and Gkioxari, Georgia},
  booktitle={Proc. {IEEE/CVF} {ICCV}},
  pages={7818--7827},
  year={2025}
}

@inproceedings{liu2025partfield,
  title={{PartField}: Learning 3D Feature Fields for Part Segmentation and beyond},
  author={Liu, Minghua and Uy, Mikaela Angelina and Xiang, Donglai and others},
  booktitle={Proc. {IEEE/CVF} {ICCV}},
  pages={9704--9715},
  year={2025}
}

@misc{deng2025geosam2,
    title={GeoSAM2: Unleashing the Power of SAM2 for 3D Part Segmentation}, 
    author={Ken Deng and Yunhan Yang and Jingxiang Sun and Xihui Liu and Yebin Liu and Ding Liang and Yan-Pei Cao},
    year={2025},
    eprint={2508.14036},
    archivePrefix={arXiv},
    primaryClass={cs.CV},
    url={https://arxiv.org/abs/2508.14036}, 
}

@misc{su2026s2am3d,
      title={S$^2$AM3D: Scale-Controllable Part Segmentation of 3D Point Clouds}, 
      author={Han Su and Tianyu Huang and Zichen Wan and Xiaohe Wu and Wangmeng Zuo},
      year={2026},
      eprint={2512.00995},
      archivePrefix={arXiv},
      primaryClass={cs.CV},
      url={https://arxiv.org/abs/2512.00995}, 
}

@inproceedings{monnier2023dbw,
  title={Differentiable Blocks World: Qualitative 3D Decomposition by Rendering Primitives},
  author={Monnier, Tom and Austin, Jake and Kanazawa, Angjoo and Efros, Alexei and Aubry, Mathieu},
  booktitle={Advances in Neural Information Processing Systems},
  volume={36},
  pages={5791--5807},
  year={2023}
}

@inproceedings{shi2024part2object,
  title={Part2Object: Hierarchical Unsupervised 3D Instance Segmentation},
  author={Shi, Cheng and Zhang, Yulin and Yang, Bin and Tang, Jiajin and Ma, Yuexin and Yang, Sibei},
  booktitle={European Conference on Computer Vision},
  pages={1--18},
  year={2024},
  organization={Springer}
}

@inproceedings{huang2024segment3d,
  title={Segment3D: Learning Fine-Grained Class-Agnostic 3D Segmentation without Manual Labels},
  author={Huang, Rui and Peng, Songyou and Takmaz, Ayca and others},
  booktitle={European Conference on Computer Vision},
  pages={278--295},
  year={2024},
  organization={Springer}
}

@inproceedings{qin2024langsplat,
  title={{LangSplat}: 3D Language Gaussian Splatting},
  author={Qin, Minghan and Li, Wanhua and Zhou, Jiawei and Wang, Haoqian and Pfister, Hanspeter},
  booktitle={Proc. {IEEE/CVF} {CVPR}},
  pages={20051--20060},
  year={2024}
}

@inproceedings{kim2024garfield,
  title={{GARField}: Group Anything with Radiance Fields},
  author={Kim, Chung Min and Wu, Mingxuan and Kerr, Justin and Goldberg, Ken and Tancik, Matthew and Kanazawa, Angjoo},
  booktitle={Proc. {IEEE/CVF} {CVPR}},
  pages={21530--21539},
  year={2024}
}

@inproceedings{ying2024omniseg3d,
  title={{OmniSeg3D}: Omniversal 3D Segmentation via Hierarchical Contrastive Learning},
  author={Ying, Haiyang and Yin, Yixuan and Zhang, Jinzhi and others},
  booktitle={Proc. {IEEE/CVF} {CVPR}},
  pages={20612--20622},
  year={2024}
}

@inproceedings{he2024ultrametric,
  title={View-Consistent Hierarchical 3D Segmentation Using Ultrametric Feature Fields},
  author={He, Haodi and Stearns, Colton and Harley, Adam W and Guibas, Leonidas J},
  booktitle={European Conference on Computer Vision},
  pages={268--286},
  year={2024}
}

@article{takmaz2025search3d,
  title={Search3D: Hierarchical Open-Vocabulary 3D Segmentation},
  author={Takmaz, Ayca and Delitzas, Alexandros and Sumner, Robert W and others},
  journal={IEEE Robotics and Automation Letters},
  year={2025},
  publisher={IEEE}
}

@article{cen2025saga,
  title={Segment any 3D Gaussians},
  author={Cen, Jiazhong and Fang, Jiemin and Yang, Chen and Xie, Lingxi and Zhang, Xiaopeng and Shen, Wei and Tian, Qi},
  journal={Proceedings of the AAAI Conference on Artificial Intelligence},
  volume={39},
  number={2},
  pages={1971--1979},
  year={2025}
}

@inproceedings{dai2025thgs,
  title={Training-Free Hierarchical Scene Understanding for Gaussian Splatting with Superpoint Graphs},
  author={Dai, Shaohui and Qu, Yansong and Li, Zheyan and Li, Xinyang and Zhang, Shengchuan and Cao, Liujuan},
  booktitle={Proc. {ACM} {MM}},
  pages={3673--3682},
  year={2025}
}

@inproceedings{gao2025partgs,
    author    = {Gao, Zhirui and Yi, Renjiao and Huang, Yuhang and Chen, Wei and Zhu, Chenyang and Xu, Kai},
    title     = {Self-Supervised Learning of Hybrid Part-Aware 3D Representations of 2D Gaussians and Superquadrics},
    booktitle = {Proc. {IEEE/CVF} {ICCV}},
    month     = {October},
    year      = {2025},
    pages     = {9649-9659}
}

@inproceedings{liang2026supergseg,
  title={{SuperGSeg}: Open-Vocabulary 3D Segmentation with Structured Super-Gaussians},
  author={Liang, Siyun and Wang, Sen and Li, Kunyi and others},
  booktitle={2026 International Conference on 3D Vision},
  pages={1650--1659},
  year={2026}
}

@article{zhan2026hi,
  author={Zhan, Chenlu and Zhang, Yufei and Wang, Gaoang and Wang, Hongwei},
  journal={IEEE Transactions on Visualization and Computer Graphics}, 
  title={{Hi-LSplat}: Hierarchical 3D Language Gaussian Splatting}, 
  year={2026},
  volume={32},
  number={7},
  pages={5518-5535},
}

@inproceedings{wang2024dust3r,
  title={{DUSt3R}: Geometric 3D Vision Made Easy},
  author={Wang, Shuzhe and Leroy, Vincent and Cabon, Yohann and Chidlovskii, Boris and Revaud, Jerome},
  booktitle={Proc. {IEEE/CVF} {CVPR}},
  pages={20697--20709},
  year={2024}
}

@inproceedings{leroy2024mast3r,
  title={Grounding Image Matching in 3D with {MASt3R}},
  author={Leroy, Vincent and Cabon, Yohann and Revaud, J{\'e}r{\^o}me},
  booktitle={European Conference on Computer Vision},
  pages={71--91},
  year={2024}
}

@inproceedings{cabon2025must3r,
  title={{MUSt3R}: Multi-View Network for Stereo 3D Reconstruction},
  author={Cabon, Yohann and Stoffl, Lucas and Antsfeld, Leonid and Csurka, Gabriela and Chidlovskii, Boris and Revaud, Jerome and Leroy, Vincent},
  booktitle={Proc. {IEEE/CVF} {CVPR}},
  pages={1050--1060},
  year={2025}
}

@inproceedings{wang2025vggt,
  title={{VGGT}: Visual Geometry Grounded Transformer},
  author={Wang, Jianyuan and Chen, Minghao and Karaev, Nikita and others},
  booktitle={Proc. {IEEE/CVF} {CVPR}},
  pages={5294--5306},
  year={2025}
}

@inproceedings{lin2026da3,
  title={Depth Anything 3: Recovering the Visual Space from Any Views},
  author={Haotong Lin and Sili Chen and Jun Hao Liew and others},
  booktitle={The Fourteenth International Conference on Learning Representations},
  year={2026}
}

@misc{wang2026vggtomega,
      title={VGGT-$\Omega$}, 
      author={Jianyuan Wang and Minghao Chen and Shangzhan Zhang and others},
      year={2026},
      eprint={2605.15195},
      archivePrefix={arXiv},
      primaryClass={cs.CV},
      url={https://arxiv.org/abs/2605.15195}, 
}

@inproceedings{fan2024lsm,
  author = {Fan, Zhiwen and Zhang, Jian and Cong, Wenyan and others},
  booktitle = {Proc. {NeurIPS}},
  pages = {40212--40229},
  title = {Large Spatial Model: End-to-End Unposed Images to Semantic 3D},
  volume = {37},
  year = {2024}
}

@misc{chen2025sab3,
  title={{SAB3R}: Semantic-Augmented Backbone in 3D Reconstruction}, 
  author={Xuweiyi Chen and Tian Xia and Sihan Xu and others},
  year={2025},
  eprint={2506.02112},
  archivePrefix={arXiv},
  primaryClass={cs.CV},
  url={https://arxiv.org/abs/2506.02112}
}

@inproceedings{zust2025panst3r,
  title={{PanSt3R}: Multi-View Consistent Panoptic Segmentation},
  author={Zust, Lojze and Cabon, Yohann and Marrie, Juliette and others},
  booktitle={Proc. {IEEE/CVF} {ICCV}},
  pages={5856--5866},
  year={2025}
}

@inproceedings{guo2025wildseg3d,
  title={{WildSeg3D}: Segment Any 3D Objects in the Wild from 2D Images},
  author={Guo, Yansong and Hu, Jie and Qu, Yansong and Cao, Liujuan},
  booktitle={Proc. {IEEE/CVF} {ICCV}},
  pages={5166--5176},
  year={2025}
}

@inproceedings{wei2025siu3r,
  author = {Qi, Xu and Wei, Dongxu and Zhao, Lingzhe and others},
  booktitle = {Advances in Neural Information Processing Systems},
  pages = {110800--110830},
  title = {{SIU3R}: Simultaneous Scene Understanding and 3D Reconstruction Beyond Feature Alignment},
  volume = {38},
  year = {2025}
}

@inproceedings{li2026iggt,
  title={{IGGT}: Instance-Grounded Geometry Transformer for Semantic 3D Reconstruction},
  author={Hao Li and Zhengyu Zou and Fangfu Liu and others},
  booktitle={Proc. {ICLR}},
  year={2026}
}

@inproceedings{zhou2026ff3r,
    author    = {Zhou, Chaoyi and Wang, Run and Luo, Feng and others},
    title     = {{FF3R}: Feedforward Feature 3D Reconstruction from Unconstrained Views},
    booktitle = {Proc. {IEEE/CVF} {CVPR} Findings},
    month     = {June},
    year      = {2026},
    pages     = {129-138}
}

@inproceedings{gong2026ov3r,
  title={{OV3R}: Open-Vocabulary Semantic 3D Reconstruction from RGB Videos},
  author={Gong, Ziren and Li, Xiaohan and Tosi, Fabio and others},
  booktitle={Proc. {IEEE/CVF} {CVPR}},
  pages={34206--34216},
  year={2026}
}

@inproceedings{hu2026pe3r,
  title={{PE3R}: Perception-Efficient 3D Reconstruction},
  author={Hu, Jie and Wang, Shizun and Wang, Xinchao},
  booktitle={Proc. {IEEE/CVF} {CVPR}},
  pages={26877--26887},
  year={2026}
}

@inproceedings{sun2026uni3r,
  title={{Uni3R}: Unified 3D Reconstruction and Semantic Understanding via Generalizable Gaussian Splatting from Unposed Multi-View Images},
  author={Sun, Xiangyu and Jiang, Haoyi and Liu, Liu and others},
  booktitle={Proc. {IEEE/CVF} {CVPR}},
  pages={33280--33290},
  year={2026}
}

@misc{barberteguy2026pano3d,
      title={{Pano3D}: Unified 3D Reconstruction and Panoptic Segmentation}, 
      author={Victor Barberteguy and Ahmet Iscen and Mathilde Caron and others},
      year={2026},
      eprint={2606.14307},
      archivePrefix={arXiv},
      primaryClass={cs.CV},
      url={https://arxiv.org/abs/2606.14307}, 
}

@inproceedings{gao2026vggts,
  title={VGGT-Segmentor: Geometry-Enhanced Cross-View Segmentation},
  author={Gao, Yulu and Zhang, Bohao and Tang, Zongheng and others},
  booktitle={Proc. {IEEE/CVF} {CVPR}},
  pages={21690--21700},
  year={2026}
}

@misc{qu2026segvggt,
      title={SegVGGT: Joint 3D Reconstruction and Instance Segmentation from Multi-View Images}, 
      author={Jinyuan Qu and Hongyang Li and Lei Zhang},
      year={2026},
      eprint={2603.19926},
      archivePrefix={arXiv},
      primaryClass={cs.CV},
      url={https://arxiv.org/abs/2603.19926}, 
}

@misc{koch2026unite,
      title={Unified Semantic Transformer for 3D Scene Understanding}, 
      author={Sebastian Koch and Johanna Wald and Hidenobu Matsuki and others},
      year={2026},
      eprint={2512.14364},
      archivePrefix={arXiv},
      primaryClass={cs.CV},
      url={https://arxiv.org/abs/2512.14364}, 
}

@misc{tian2025uniforward,
      title={UniForward: Unified 3D Scene and Semantic Field Reconstruction via Feed-Forward Gaussian Splatting from Only Sparse-View Images}, 
      author={Qijian Tian and Xin Tan and Jingyu Gong and Yuan Xie and Lizhuang Ma},
      year={2025},
      eprint={2506.09378},
      archivePrefix={arXiv},
      primaryClass={cs.CV},
      url={https://arxiv.org/abs/2506.09378}, 
}

@misc{li2025semanticsplat,
      title={SemanticSplat: Feed-Forward 3D Scene Understanding with Language-Aware Gaussian Fields}, 
      author={Qijing Li and Jingxiang Sun and Liang An and others},
      year={2025},
      eprint={2506.09565},
      archivePrefix={arXiv},
      primaryClass={cs.CV},
      url={https://arxiv.org/abs/2506.09565}, 
}

@misc{wang2024gsemsplat,
      title={GSemSplat: Generalizable Semantic 3D Gaussian Splatting from Uncalibrated Image Pairs}, 
      author={Xingrui Wang and Cuiling Lan and Hanxin Zhu and Zhibo Chen and Yan Lu},
      year={2024},
      eprint={2412.16932},
      archivePrefix={arXiv},
      primaryClass={cs.CV},
      url={https://arxiv.org/abs/2412.16932}, 
}

@misc{liao2026unisem,
      title={UniSem: Generalizable Semantic 3D Reconstruction from Sparse Unposed Images}, 
      author={Guibiao Liao and Qian Ren and Kaimin Liao and others},
      year={2026},
      eprint={2603.17519},
      archivePrefix={arXiv},
      primaryClass={cs.CV},
      url={https://arxiv.org/abs/2603.17519}, 
}

@article{mcinnes2017hdbscan,
  title={{HDBSCAN}: Hierarchical Density Based Clustering.},
  author={McInnes, Leland and Healy, John and Astels, Steve and others},
  journal={J. Open Source Softw.},
  volume={2},
  number={11},
  pages={205},
  year={2017}
}

@article{umeyama1991umeyama,
  title={Least-Squares Estimation of Transformation Parameters between Two Point Patterns},
  author={Umeyama, Shinji},
  journal={IEEE Transactions on pattern analysis and machine intelligence},
  volume={13},
  number={4},
  pages={376--380},
  year={1991},
  publisher={IEEE}
}

@inproceedings{tao2026carf,
  author    = {Tao, Yuwen and Zhou, Kanglei and Tan, Xin and Xie, Yuan},
  title     = {Camera-Aware Cross-View Alignment for Referring {3D} Gaussian Splatting Segmentation},
  booktitle = {Proc. {IEEE} {ICME}},
  year      = {2026}
}

@inproceedings{tao2026geocga,
  author    = {Tao, Yuwen and Zhou, Kanglei and Li, Chang and Wang, Liyuan},
  title     = {Geometry-Aware Cross-Modal Graph Alignment for Referring Segmentation in {3D} Gaussian Splatting},
  booktitle = {Proc. {IEEE/CVF} {CVPR} (CVPR)},
  pages     = {20433--20442},
  year      = {2026}
}

@inproceedings{wang2023rip,
  author    = {Wang, Yuze and Wang, Junyi and Qu, Yansong and Qi, Yue},
  title     = {{RIP-NeRF}: Learning Rotation-Invariant Point-based Neural Radiance Field for Fine-grained Editing and Compositing},
  booktitle = {Proc. {ACM} {ICMR}},
  pages     = {125--134},
  year      = {2023},
  doi       = {10.1145/3591106.3592276}
}

@inproceedings{qu2023sg_nerf,
  author    = {Qu, Yansong and Wang, Yuze and Qi, Yue},
  title     = {{SG-NeRF}: Semantic-Guided Point-Based Neural Radiance Fields},
  booktitle = {2023 IEEE International Conference on Multimedia and Expo (ICME)},
  pages     = {570--575},
  year      = {2023}
}

@article{wang2024scarf,
  author  = {Wang, Yuze and Wang, Junyi and Wang, Chen and Duan, Wantong and Bao, Yongtang and Qi, Yue},
  title   = {{SCARF}: Scalable Continual Learning Framework for Memory-efficient Multiple Neural Radiance Fields},
  journal = {Computer Graphics Forum},
  volume  = {43},
  number  = {7},
  pages   = {e15255},
  year    = {2024},
  doi     = {10.1111/cgf.15255}
}

@misc{wang2024wegsinthewildefficient3d,
  author        = {Wang, Yuze and Wang, Junyi and Qi, Yue},
  title         = {{WE-GS}: An In-the-wild Efficient {3D} Gaussian Representation for Unconstrained Photo Collections},
  year          = {2024},
  eprint        = {2406.02407},
  archivePrefix = {arXiv},
  primaryClass  = {cs.CV}
}

@article{wang2025look,
  author  = {Wang, Yuze and Wang, Junyi and Gao, Ruicheng and Qu, Yansong and Duan, Wantong and Yang, Shuo and Qi, Yue},
  title   = {Look at the Sky: Sky-Aware Efficient {3D} Gaussian Splatting in the Wild},
  journal = {IEEE Transactions on Visualization and Computer Graphics},
  volume  = {31},
  number  = {5},
  pages   = {3481--3491},
  year    = {2025},
  doi     = {10.1109/TVCG.2025.3549187}
}

@article{wang2020evidential,
  author  = {Wang, Yuze and Zhang, Jindong and Qiao, Jiale},
  title   = {An Information Entropy-Based Method of Evidential Source Separation and Refusion},
  journal = {IEEE Sensors Journal},
  year    = {2020},
  volume  = {20},
  number  = {1},
  pages   = {77--84},
  doi     = {10.1109/JSEN.2019.2940519}
}

@misc{jiang2026trace,
  title         = {{TRACE-GS}: On-Policy Trajectory Distillation with Privileged Geometric Conditioning for Sparse-View {3DGS} Restoration},
  author        = {Jiang, Linlian and Xi, Yuchen and Pinon, Sadman Rakib and Yang, Ruigang and Wang, Yang and Zuo, Xinxin},
  year          = {2026},
  eprint        = {2608.10286},
  archivePrefix = {arXiv},
  primaryClass  = {cs.CV}
}

@InProceedings{Wang_2026_CVPR_Urban_GS,
  author    = {Wang, Meng and Xia, Changqun and Wang, Yuze and Wang, Junyi and Duan, Wantong and Xie, Xinxiong and Qi, Yue},
  title     = {{Urban-GS}: A Unified {3D} Gaussian Splatting Framework for Compact and High-Fidelity Aerial-to-Street Reconstruction},
  booktitle = {Proc. {IEEE/CVF} {CVPR}},
  year      = {2026},
  pages     = {33207--33216}
}

@inproceedings{bao2025seg,
  title     = {{Seg-Wild}: Interactive Segmentation Based on {3D} Gaussian Splatting for Unconstrained Image Collections},
  author    = {Bao, Yongtang and Tang, Chengjie and Wang, Yuze and Li, Haojie},
  booktitle = {Proc. {ACM} {MM}},
  pages     = {8567--8576},
  year      = {2025}
}
}

\end{document}